# Applying the Blackwell-Cover Guessing Strategy to Multi-Armed Bandits

By James D. Stein

Department of Mathematics and Statistics, California State University (Long Beach)

**Abstract –** The Blackwell-Cover Guessing Strategy for Bernoulli trials (which can be thought of as the arms of a multi-armed bandit) allows us to guess which of two Bernoulli trials has the higher success probability by combining a random variable with a single observation of one of the trials. In this paper we investigate variations of this strategy when we have either more than two trials, more than a single observation, or both. We restrict ourselves to situations in which there are at most as many observations as there are bandit arms, as there is an extensive literature on strategies such as Thompson sampling when the number of observations greatly outnumber the number of arms. Two classically-used methods for determining the best competitor via head-on-head matches are King of the Hill and tournament. We investigate both in the context of the Blackwell-Cover Guessing Strategy, and include a tournament simulation program.

## Introduction

The Blackwell-Cover Guessing Strategy (BCGS) appears directly in ([2]) and inferentially in ([1]), and was originally proposed as a way of guessing the larger of two numbers when only one of them is observed. In the Introduction, we adapt this procedure to guess the largest of N Bernoulli trials, given a single observation of one of the trials. We think of the Bernoulli trials as coins, with heads probabilities being their success probabilities.

The general case we are considering would be when we have N coins and can make k observations. However, there is an extensive literature evaluating various strategies when k is large when compared with N ([4]). In this paper, we will only look into strategies where $k \leq N$.

Suppose that we are given N coins. One of those coins has the largest heads probability p, the heads probabilities of the other coins are $q_1, \ldots, q_{N-1}$. Choose one of those coins equiprobably and flip it. There are three possible guessing strategies. The first is to assume that if it flips heads, guess that this coin is the one with heads probability p, and if it flips tails, guess equiprobably that one of the **other** coins has the largest heads probability. The second is to assume that if it flips tails, we might have chosen the coin with heads probability but got unlucky, and so guess equiprobably that any coin has the largest heads probability. The third is to choose two coins equiprobably from the collection, use the BCGS for two coins to guess which of the two has the higher heads probability, and guess that this is the coin with the largest heads probability.

To evaluate the success probability of the first strategy, note that with probability 1/N we choose to flip the coin with heads probability p.. The combined probability of making the correct guess via this route is p/N. If we choose to flip $q_k$, we need it to land tails AND also to choose the coin with heads probability p from among the **other** coins; the combined probability of this occurring is $\frac{1}{N-1}(1 - q_{k)}$. The success probability of this strategy is therefore

$$\frac{p}{N} + \frac{1}{N}\sum_{k=1}^{N-1} \frac{1}{N-1}(1 - q_k) = \frac{1}{N}\left(1 + p - \text{avg}(q_1, \ldots, q_{N-1})\right) > \frac{1}{N}$$

For the second strategy, the only difference is that we choose equiprobably among all coins when the coin in question flips tails. The success probability of this strategy is seen to be

$$\frac{p}{N} + \frac{1}{N}(\sum_{k=1}^{N-1} \frac{1}{N}(1 - q_k) + \frac{1-p}{N}) = \frac{1}{N}\left(1 + p - \text{avg}(p, q_1, \ldots, q_{N-1})\right) > \frac{1}{N}$$

As the average in the second expression is larger than the average in the first expression, the first strategy is superior to the second. This is a recurrent situation, and the answer is always the same – in case of a flip landing tails, it is better to guess from among the other coins than from all coins. So when we encounter the problem of guessing which coin has the largest heads probability, we shall exclude those coins which have flipped tails most frequently from consideration.

Finally, there are $N(N-1)/2$ equally likely pairs of competitors, and $N-1$ of those pairs will have $p$ has a combatant. The probability that we will successfully guess the winner of a Blackwell match between $p$ and $q_j$ is $(1+p-q_j)/2$. So the probability of correctly guessing $p$ is

$$\frac{2}{N(N-1)}\sum_{j=1}^{N-1}\frac{1+p-q_j}{2}=\frac{1}{N}(1+p-\mathrm{avg}(q_1,\ldots,q_{N-1}))$$

So the first and third strategies have the same overall success probability.

## Section I – Strategies Making Two Observations

### Two Coins

It is generally understood that when one can make more than one observation, it is better to flip more coins a fewer number of times than to flip fewer coins a greater number of times. To help appreciate this, we contrast two different strategies in the case where we only have two coins with heads probabilities $p$ and $q$, where $p > q$.

In the first strategy, we choose one of the two coins equiprobably and flip it. If it lands heads, we flip it again, If it lands tails, we flip the other. We guess that that if a coin flips heads twice, it has heads probability $p$, and if one coin flips heads and the other tails, the coin that flips heads had heads probability p. We flip a fair coin to guess which coin has heads probability p if both coins flip the same, or if the same coin flips both heads and tails.

| $1^{st}$ coin | $1^{st}$ flip | $2^{nd}$ coin | $2^{nd}$ flip | **Comb Prob** | correct guess |
|---|---|---|---|---|---|
| p | H | p | H | $½ p^2$ | 1 |
| p | H | p | T | $½ p(1-p)$ | ½ |
| p | T | q | H | $½ (1-p)q$ | 0 |
| p | T | q | T | $½ (1-q)(1-p)$ | ½ |
| q | H | q | H | $½ q^2$ | 0 |
| q | H | q | T | $½ q(1-q)$ | ½ |
| q | T | p | H | $½(1-q)p$ | 1 |
| q | T | p | T | $½ (1-q)(1-p)$ | ½ |

The probability of success for this strategy is $½ + ¼ (p-q)(1+p+q)$. The single observation success probability of BCGS is $½ + ½ (p-q)$, so this two-observation strategy is superior to BCGS iff $p+q > 1$.

The second strategy is to flip each coin once. If one lands heads and the other tails, guess that the one that lands heads has the larger heads probability. If both land heads, or both land tails, flip a fair coin to decide which coin has heads probability p. This strategy is successful with probability $p(1-q) + ½ (pq + (1-p)(1-q)) = ½ + ½(p-q)$ – exactly the same as the one-observation BCGS.

## Three Coins

We assume that the three heads probabilities are $p > q > r$.

There are at least two strategies available. The first, which we term the balanced observations strategy (BOS), is to pick two of the three coins and flip them. If both land tails, guess that the other coin is $p$. If only one lands heads, guess that it is $p$. If they both land heads, flip a fair coin.

Case I (The two coins flipped are $p$ and $q$)

- IA (both land tails) – probability of correct guess is 0
- IB (one lands heads) – probability of correct guess is $p (1 - q)$
- IC (both land heads) – probability of correct guess is $½ pq$

Case II (The two coins flipped are $p$ and $r$)

- IA (both land tails) – probability of correct guess is 0
- IB (one lands heads) – probability of correct guess is $p (1 - r)$
- IC (both land heads) – probability of correct guess is $½ pr$

Case III (The two coins flipped are $q$ and $r$)

- IA (both land tails) – probability of correct guess is $(1 - q) (1 - r)$
- IB (one lands heads) – probability of correct guess is 0
- IC (both land heads) – probability of correct guess is 0

Overall probability of correct guess is

$$
\begin{aligned}
1/3 ((1 - q) (1 - r) + p (2 - q - r) + ½ p (q + r)) &= 1/3 (1 + 2p - q - r + qr - ½ p(q + r)) \\
&= 1/3 (1 + 2p + qr - (q + r)(1 + ½ p))
\end{aligned}
$$

We now show that this is always greater than one observation BCGS. To do this, we need to show that $1/3 (1 + 2p + qr - (q + r)(1 + ½ p)) > 1/3 (p - (q+r)/2)$. This is equivalent to showing that $p + qr > (q + r) (½ (1+p))$, or $p > (q + r - 2qr)/(2 - q - r)$. When $r = q$, this is equivalent to showing $p > 2q(1-q)/(2(1-q)) = q$, which we know to be true.

Let $X = (q + r - 2qr)/(2 - q - r)$. Then

$$\frac{dX}{dr} = \frac{(2 - q - r)(1 - 2q) - (q + r - 2qr)(-1)}{(2 - q - r)^2} = \frac{2(q + 1)^2}{(2 - q - r)^2} > 0$$

This shows that X increases as r increases – and therefore reaches a maximum value when $r = q$, at which point $p > X$. So $p > X$ as long as $p > q > r$, and so guessing using two observation BOS always yields better tesults than one observation BCGS.

Let $B(x,y) = ½(1+x-y)$, the success probability of guessing that x is the larger of two success probabilities x and y/ Woth this notation, letting $C(n,k)$ be the binomial coefficient, we can rewrite the formula for the probability of a successful guess using BCGS as

$$\frac{2}{N(N-1)} \sum_{j=1}^{N-1} \frac{1 + p - q_j}{2} = \frac{1}{C(N,2)} \sum_{j=1}^{N-1} B(p, q_j)$$

An alternative strategy is Blackwell-Cover King of the Hill (KOTH). Pick two coins at random and play a Blackwell-Cover match between them. The winner advances to a Blackwell-Cover match against the remaining coin, and the winner of this match is guessed to be p.

There are three possible first-round matches – p vs q, p vs r, or q vs p. The routes to victory for p in the first two cases are the same = p must win matches against both q and r, combined probability $B(p,q)B(p,r)$. If the first round match is q vs r, p must beat the winner of that match. So the probability that p will be KOTH is

$$1/3\ (2B(p,q)B(p,r) + B(q,r)B(p,q) + B(r,q)B(p,r))$$

Neither two observation KOTH or two observation BOS dominates the other, as the following table indicates.

| p | q | r | 2 observation BOS | 2 observation KOTH |
|---|---|---|---|---|
| 0.74 | 0.28 | 0.06 | 0.6664 | 0.6769 |
| 0.94 | 0.92 | 0.34 | 0.4622 | 0.4468 |

## Section II – King of the Hill (KOTH) for N Coins and a Simplifying Assumption

We have seen in the previous section that even in the 3-coin, 2 observation case, the formula for Blackwell-Cover KOTH is somewhat complicated. Although it is possible to recursively define a formula for exact evaluation of the probability that the winner of a KOTH contest will be p, the coin with the largest heads probability, we shall not bother to do so, as to evaluate this probability requires looking at the $N!/2$ permutations in which the Blackwell-Cover matches could possibly occur. Instead, we shall introduce the following simplifying assumption – assume that, of the N coins, one has heads probability p, and all the others have heads probability $q < p$.

### Blackwell-Cover King-of-the-Hill

Case I – k coins, k-1 observations.

Pick an order for the k coins. Blackwell-Cover match the first two, and then recursively Blackwell-Cover match the winner of Blackwell-Cover match j with the winner of Blackwell-Cover j+1. If p is one of the first two in the order, then p must win k-1 Blackwell matches – if k is in position 3, p must win k-2 Blackwell matches, etc. The probability that p will emerge victorious from this process is

$$\frac{2}{k}B(p,q)^{k-1} + \frac{1}{k}\left(B(p,q)^{k-2} + B(p,q)^{k-3} + \cdots + B(p,q)\right)$$

Write $\frac{2}{k}B(p,q)^{k-1} = \frac{1}{k}B(p,q)^{k-1} + \frac{1}{k}B(p,q)^{k-1}$. Then the probability that p will emerge victorious from this process is

$$\frac{1}{k}B(p,q)^{k-1} + \frac{1}{k}\left(B(p,q)^{k-1} + B(p,q)^{k-2} + \cdots + B(p,q)\right)$$

$$= \frac{1}{k}B(p,q)(B(p,q)^{k-2} + \frac{1 - B(p,q)^{k-1}}{1 - B(p,q)})$$

Case 2 – N coins, k-1 observations, $k-1<N$.

Pick a subset of cardinality k from the N coins, and go to Case 1. If p does not belong to the chosen subset of cardinality k, the probability of p winning the KOTH is 0. If p does belong to the chosen subset of cardinality k, the Case 1 formula applies.

The probability that p will belong to the chosen subset is $C(N-1,k-1)/C(N,k) = (N-1)!/((k-1)!(N-1-(k-1))!) \times (k!(N-k)!/N!) = k/N$. So the probability that p will win the match is

$$= \frac{1}{N}B(p,q)(B(p,q)^{k-2} + \frac{1 - B(p,q)^{k-1}}{1 - B(p,q)})$$

From an intuitive standpoint, the probability that the winner of a KOTH contest is the coin with the highest heads probability depends upon the mean number of contests necessary to emerge victorious. In Case 1, where there are k coins with k-1 observations, the coin with heads probability will be selected in position 1 or 2 with probability 2/k, and in this case must win k-1 Blackwell-Cover matches. If selected in position j, that coin must win k-1-j matches. The mean number of matches that must be won is $(2(k-1) + (k-2) + \quad + 1)/k = (k-1)(k+2)/(2k)$ matches.

One way to possibly reduce the mean number of matches that the coin p must win is to have a preliminary round (or rounds), and have the winners meet. If there are k coins and $k = k_1k_2$, one could create an initial round consisting of $k_1$ KOTH contests, each with $k_2$ competitors. The winners meet in a final round KOTH with $k_1$ competitors.

The total number of observations will be $k_1(k_2-1) + (k_1-1) = k_1k_2 - 1$, the same number as would be required for a straight KOTH competition with $k = k_1k_2$ competitors. In order for the two-stage competition to have a mean number of matches to victory lower than the direct competition, we would therefore require

$$\frac{(k_2-1)(k_2+2)}{2k_2} + \frac{(k_1-1)(k_1+2)}{2k_1} < \frac{(k_1k_2-1)(k_1k_2+2)}{2k_1k_2}$$

Multiplying both sides by $2k_1k_2$ and simplifying yields

$$\mathrm{k_1k_2}^2 + \mathrm{k_1}^2\mathrm{k_2} - 2(\mathrm{k_1} + \mathrm{k_2}) < (\mathrm{k_1k_2})^2 - \mathrm{k_1k_2} - 2$$

The graph below is of the equation

$$\mathrm{k_1k_2}^2 + \mathrm{k_1}^2\mathrm{k_2} - 2(\mathrm{k_1} + \mathrm{k_2}) - ((\mathrm{k_1k_2})^2 - \mathrm{k_1k_2} - 2) = 0$$

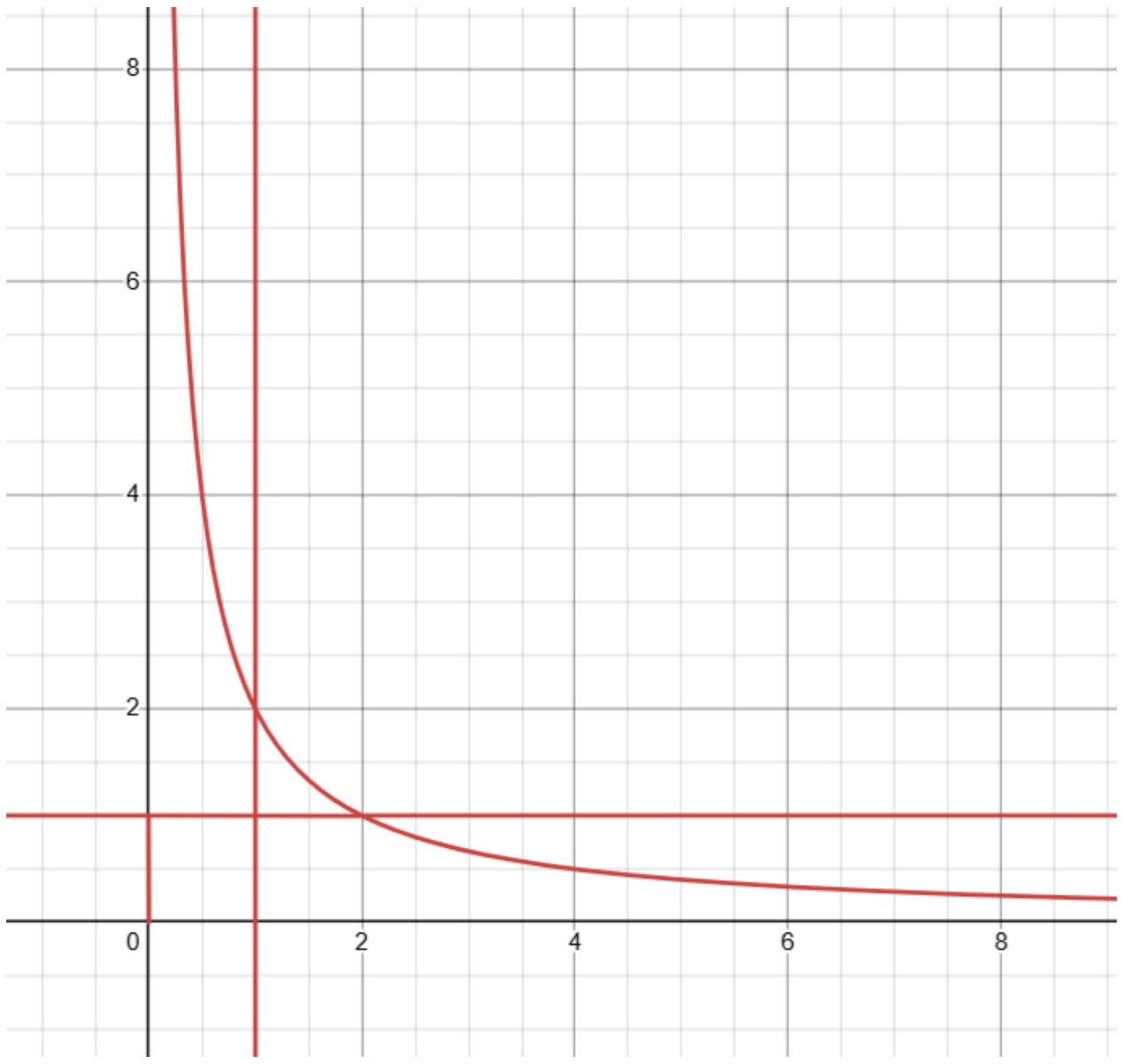

Note that (2,2) satisfies the above inequality, and the graph shows that every integer pair $(k_1,k_2)$ with both integers greater than 1 satisfies the above inequality.

This shows that it is better to run as many preliminary rounds in a KOTH competition as possible, which leads naturally into the next section.

## Section III = Blackwell-Cover Tournaments

A standard tournament has k rounds and $2^k$ competitors. The competitors play matches, the losers are eliminated, and the winners go on to play matches until only one competitor has never lost a match. We can think of each match as an observation, the tournament requires $2^k - 1$ observations.

We start by examining the situation where we have $2^k$ coins and are allowed $2^k - 1$ flips to guess the coin with the highest heads probability. We randomly construct a drawsheet and conduct a tournament using Blackwell-Cover matches to determine the winner and loser. Pick one of the coins equiprobably and flip it; if it lands heads it is the winner and if it lands tails, the other coin is the winner. Each flip determines a loser, so the $2^k - 1$ flips suffice to eliminate all but one of the coins. We guess that coin has the largest heads probability.

## Drawsheets

For those unfamiliar with tournament competitions, the drawsheet for a 16 team single elimination (each match determines a loser, who is eliminated from the tournament) drawsheet is printed at the top of the next page.

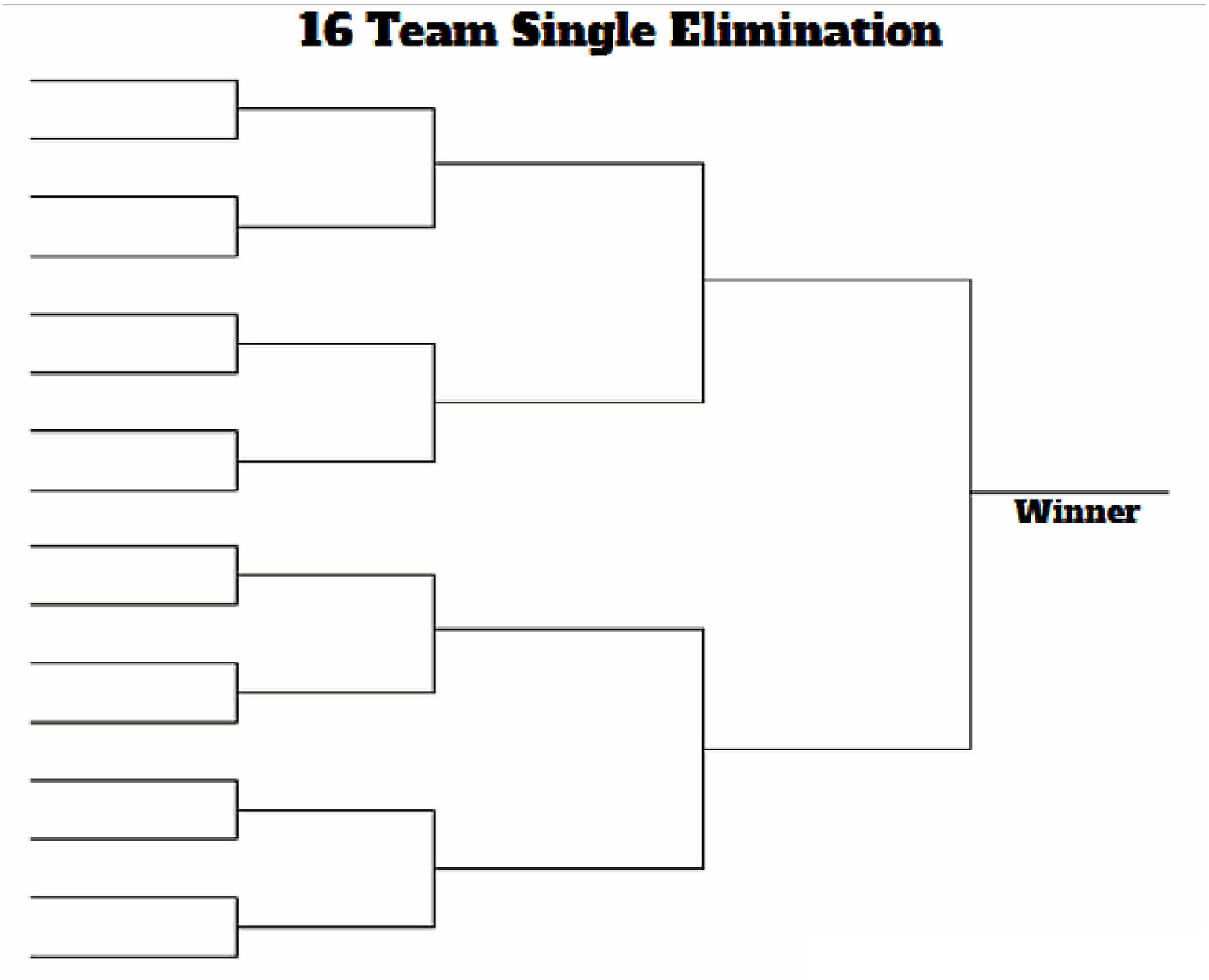

As anyone who follows sports knows, the draw matters. Suppose that there are 4 coins in a tournament, with heads probabilities 0.9, 0.8, 0.1 and 0.1. If the first round matches the coin with heads probability 0.9 against the coin with heads probability 0.8, the coin with heads probability 0.9 will advance to the second round with probability 0.55, and will win the next round with probability 0.9 – a combined probability of 0.495 of winning the tournament. However, if the first round matches the coin with heads probability 0.9 against one of the coins with heads probability 0.1, it will advance to the second round with probability 0.9. The probability that the final round will match it against the coin with heads probability 0.8 is 0.85. So the probability that it will win the tournament is 0.85 x 0.55 + 0.15 x 0.9 = 0.6025.

**Def.** Two drawsheets essentially differ in round k of a tournament if there is a $k^{th}$ round match that can be played in one but not the other. For example, a 4-player drawsheet in which A plays B and C plays D in the first round essentially differs in the first round from the drawsheet in which A plays C and B plays D in the first round.

Suppose that the top half of drawsheet 1 consists of matches where A plays B and C plays D, and the bottom half consists of matches where E plays F and G plays H. Suppose that the top half of drawsheet 2 consists of matches where A plays B and E plays F, and the bottom half consists of matches where C plays D and G plays H. The two drawsheets do not essentially differ in the first round but they do in the second, as A could play D in the second round of drawsheet 1 but this match cannot occur in the second round of drawsheet 2.

Two drawsheets are essentially different if they essentially differ in some round.

**Theorem 1 –** For a standard tournament of $2^N$ competitors, there are $\frac{(2^N)!}{2^{2^N-1}}$ essentially different drawsheets.

**Pf.** By induction. Trivial for $N=1$, for $N=2$ there are 3 essentially different drawsheets in the first round, depending on whether A plays B, C, or D in the first round.

We now show an algorithm for constructing all 315 different 8 player-drawsheets, and extend the idea to the inductive step. Assume the players are 1 through 8. Drawsheet positions are from 1 to 8 top to bottom.

Pick a combination C of 4 from the numbers $E = \{1,2,\ldots,8\}$. Create 9 drawsheets as follows. We know that for each collection of 4 players, there are 3 essentially different drawsheets. So the total number of ways of creating a top half and a bottom half of an 8 player drawsheet is 3 x 3 = 9. Using C and E \ C as the two collections of 4 players, let whichever of C and E \ C contains 1 be the top half. The total number of drawsheets thus created is C(8,4)/2 x 9 = 315.

Now assume inductively that for a standard tournament of $2^N$ competitors, there are $\frac{(2^N)!}{2^{2^N-1}}$ essentially different drawsheets. Given $2^{N+1}$ competitors, pick a combination C of $2^N$ players, create top and bottom halves as in the example above, and let the top half contain player 1. The total number of drawsheets created is

$$(C(2^{N+1},2^N)/2) \text{ x } (\frac{(2^N)!}{2^{2^N-1}})^2 = \frac{(2^{N+1})!}{((2^N)!)^2 \times 2} \times (\frac{(2^N)!}{2^{2^N-1}})^2$$

$$= \frac{(2^{N+1})!}{2} \times (\frac{1}{2^{2^N-1}})^2 = \frac{(2^{N+1})!}{2^{2^{N+1}-1}}$$

This proves the result. █

The number of essentially different drawsheets for a 16-player single elimination tournament is 638,512,875. As a result, there are two different approaches to obtaining results on the performance of a tournament structure for guessing the coin with the largest heads probability. We can simplify the problem for a theoretical approach, as was done for KOTH, and we can use Monte Carlo simulations. We will use the same simplification as we did for KOTH, and supply a tool for Monte Carlo simulations in the next section.

## Tournament Structure for N Coins and k Flips, k < N

Choose n such than $2^n-1 \geq k \geq 2^{n-1}$. We will use $2^{n-1}-1$ of the flips to run a tournament T consisting of $2^{n-1}$ coins. We have an excess of $k+1-2^{n-1}$ flips to use, which we do in Blackwell-Cover matches to determine $k+1-2^{n-1}$ coins which will be entered in T. There will be $2k+2-2^n$ coins involved in these Blackwell-Cover matches, which leaves us with $N-(2k+2-2^n) = N+2^n-2k-2$ coins to fill the $2^{n-1}-(k+1-2^{n-1}) = 2^n-k-1$ positions still available in T.

Note that $(N+2^n-2k-2) - (2^n-k-1) = N - k - 1 \geq 0$, so there are enough coins to fill all the positions still available in T.. A coin has a probability of $\alpha = (2^n-k-1)/N$ of being randomly selected to advance to the second round It has a probability of $\beta = 2(k+1-2^{n-1})/N$ of being selected to play a Blackwell-Cover match in the first round.

Notice that, in the simplified case where there is one coin with heads probability p, and all the rest have heads probability $q < p$, the probability of the coin with heads probability p winning the tournament is independent of the drawsheet used for the tournament. In order to win the tournament, a coin must either be randomly selected to advance to the second round and win n-1 consecutive Blackwell-Cover matches, or be randomly selected to play a Blackwell-Cover match in the first round and win n consecutive Blackwell-Cover matches. If $B(p,q) = ½ + ½ (p-q)$, the probability of p winning the tournament is

$$\alpha B(p,q)^{n-1} + \beta B(p,q)^n = B(p,q)^{n-1} (\alpha + \beta B(p,q))$$

**Theorem 2 –** Let $T(p,q_1,\ldots,q_n)$ denote the probability of a coin with heads probability p winning n consecutive Blackwell-Cover matches against each of the coins $q_1, \ldots, q_n$, where $q_k < p$ for all k. Let q be the mean of $q_1, \ldots, q_n$. Then $B(p,q)^n \geq T(p,q_1,\ldots,q_n)$.

**Proof –** Dividing each side of the presumed inequality by factor $1/2^n$ reduces the problem to showing that $(1+p-q)^n \geq (1+p-q_1) (1+p-q_2)\ldots (1+p-q_n)$. To show this, we use the fact that the geometric mean of a set of positive numbers (which all the $1+p-q_k$ are) is less than or equal to the arithmetic mean ([3]). So

$$(\prod_{k=1}^{n}(1+p-q_k))^{1/n} \leq \frac{1}{n}\sum_{k=1}^{n}(1+p-q_k)$$

$$= \sum_{k=1}^{n}\left(\frac{1+p}{n}-\frac{q_k}{n}\right)$$

$$= 1+p-\frac{\sum_{k=1}^{n} q_k}{n}$$

Raising both sides to the $n^{th}$ power completes the proof. █

When this result is combined with the previous one, we have the following corollary.

**Cor. 2.1 -** Suppose that two tournaments $T_1$ and $T_2$ have a coin with the same highest heads probability p. Suppose that all the coins in $T_2$ other than the coin with heads probability p have a heads probability equal to the average heads probability of the coins in $T_1$ other than the coin with heads probability p. Then the probability of the coin with heads probability p winning $T_2$ is greater than the coin with heads probability p winning $T_1$.

## Section IV – Simulations

As noted in the previous section, a rigorous analysis of the general tournament problem might not be tractable. Simulations may provide some insight, and this section consists of a program written to achieve this.

The program is written in Just Basic, a downloadable Basic available from the following website.

https://www.justbasic.com/download.html

The advantage of Just Basic is that all one needs to do is copy and paste the program to the Just Basic startup page, and it is immediately ready to run. The portion to be copied and pasted will be between two lines of asterisks (***) at the end of a brief description of the program and a sample run.

The program simulates a tournament with either 2, 3, 4, 5 or 6 rounds (an n-round tournament has $2^n$ coins as entrants), with winners determined by Blackwell-Cover matches. The coins may have random or user-determined heads probabilities. The heads probabilities are given an integer label, and a random permutation of the integers from 1 to $2^n$ determines the drawsheet each time an individual tournament is played.

## A Sample Program Run

number of rounds (6 or less)? 4

number of tournaments? 10000

random probabilities (y/n)? y

| | |
|---|---|
| 1 | 0.894 |
| 2 | 0.578 |
| 3 | 0.165 |
| 4 | 0.196 |
| 5 | 0.885 |
| 6 | 0.01 |
| 7 | 0.738 |
| 8 | 0.065 |
| 9 | 0.179 |
| 10 | 0.703 |
| 11 | 0.107 |
| 12 | 0.481 |
| 13 | 0.564 |
| 14 | 0.984 |
| 15 | 0.759 |
| 16 | 0.422 |

maximum probability: 0.984

average of others: 0.4497

max prob vs constant average guess probability: 0.3463

| coin # | heads | Round 1 | Round 1 | Round 2 | Round 3 | Round 4 | Round 5 | Round 6 |
|---|---|---|---|---|---|---|---|---|
| | prob | loss | survive | survive | survive | survive | survive | survive |
| 1 | 0.894 | 0.2827 | 0.2350 | 0.1849 | 0.1303 | 0.1671 | | |
| 2 | 0.578 | 0.4389 | 0.2848 | 0.1563 | 0.0747 | 0.0453 | | |
| 3 | 0.165 | 0.6772 | 0.2333 | 0.0681 | 0.0165 | 0.0049 | | |
| 4 | 0.196 | 0.6532 | 0.2491 | 0.0751 | 0.0176 | 0.0050 | | |
| 5 | 0.885 | 0.2833 | 0.2428 | 0.1861 | 0.1203 | 0.1675 | | |
| 6 | 0.010 | 0.7531 | 0.1994 | 0.0412 | 0.0058 | 0.0005 | | |
| 7 | 0.738 | 0.3613 | 0.2639 | 0.1779 | 0.1014 | 0.0955 | | |
| 8 | 0.065 | 0.7260 | 0.2139 | 0.0482 | 0.0101 | 0.0018 | | |

| | | | | | | |
|---|---|---|---|---|---|---|
| 9 | 0.179 | 0.6586 | 0.2491 | 0.0713 | 0.0172 | 0.0038 |
| 10 | 0.703 | 0.3884 | 0.2702 | 0.1744 | 0.0912 | 0.0758 |
| 11 | 0.107 | 0.6964 | 0.2326 | 0.0573 | 0.0116 | 0.0021 |
| 12 | 0.481 | 0.5001 | 0.2881 | 0.1270 | 0.0552 | 0.0296 |
| 13 | 0.564 | 0.4730 | 0.2724 | 0.1457 | 0.0632 | 0.0457 |
| 14 | 0.984 | 0.2328 | 0.2122 | 0.1805 | 0.1418 | 0.2327 |
| 15 | 0.759 | 0.3546 | 0.2652 | 0.1774 | 0.0977 | 0.1051 |
| 16 | 0.422 | 0.5204 | 0.2880 | 0.1286 | 0.0454 | 0.0176 |

The first three lines are self-explanatory user prompts. Since a 4 round (16 coins) tournament was chosen as well as randomly selected probabilities, the next 16 lines represent the randomly selected probabilities. Coin #14 has the largest heads probability (0.984), and the average heads probability of the other 15 coins is 0.4497. In accordance with formulas deve;oped in Section III, the probability that a coin with heads probability 0.984 will win a tournament in which all other coins have heads probability 0.4497 is 0.3463.

By consulting the concluding table, we see that Coin #14 loses in the first round with probability 0.2328, in the second (quarterfinal) round with probability 0.2122, in the third (semifinal) round with probability 0.1805, in the fourth (final) round with probability 0.1418, and wins the tournament with probability 0.2327.

## Program Listing with Run Instructions

1) Open Just Basic

2) Click on file

3) Click on New BASIC Source File

4) Copy portion of this article between two lines of asterisks (***)

5) Paste into blank page you see when you clicked on New BASIC Source File

6) Click on blue right-pointing arrow on top line

7) Program will now run

```
******************************************************************************



100 rem two successive Blackwell matches
110 rem coin #1 has highest heads probability
120 rem play matches
130 rem TOTALS(j,k) = # of tournaments in which BT(j) eliminated round k+1
140 rem  allows for stable or random drawsheets
150 rem
160 rem

180 rem randomize .0902

200 dim BT(100),XBT(100),ROUND(100) ' BT(k) = heads probability  XBT(k) is stored probabilities   ROUND(k)=round eliminated
210 dim PERMUTE(100),INVPERM(100),TOTALS(100,10)

260 input "number of rounds (6 or less)? ";Nrndz
265 input "number of tournaments? ";Ntrial
```

```
270 NBTs=2^Nrndz ' number of Bernoulli Trials in each tournament
280 Nrounds=int(.999+log(NBTs)/log(2))

300 input "random probabilities (y/n)? ";qq$
305 print
310 if left$(qq$,1)="y" then 380
320 for k=1 to NBTs
330 print "input proability ";k;:input XBT(k)
340 next k
350 print:gosub 54000:goto 400
380 gosub 51000 ' generate random probabilities

400 rem
410 print:print "maximum probability: ";ROUNDVAL(max)
420 print:print "average of others: ";ROUNDVAL(avg):zz=BLACKWELL(max,avg)
430 print:print "max prob vs constant average guess probability: ";ROUNDVAL(zz^Nrounds):print

450 print "coin #         heads      Round 1    Round 1   Round 2   Round 3   Round 4   Round 5   Round 6"
460 print "                 prob         loss          survive    survive     survive    survive    survive   survive":print
```

```
500 for j=1 to NBTs:ROUND(j)=0:next j

600 gosub 53000 ' generate drawsheet

2000 kround=1

2100 gosub 50000

3000 rem print:gosub 43000 ' print player elimination notices

4000 kround=kround+1
4100 if kround<=Nrounds then 2100

5000 gosub 52000

6000 tourneys=tourneys+1
6100 if tourneys<Ntrial then 500

9000 stop

43000 for j=1 to NBTs
43100 zz$=STR$(int(1000*BT(j))):zz$="0."+right$("000"+zz$,3)
```

```
43200 rem print j;"  ";zz$;"   ";ROUND(j)
43300 next j
43400 rem print
43900 return

50000 rem play round kround of tournament

50100 match=0 ' determines when match is to be played
50200 for k=1 to NBTs
50300 if ROUND(k)<kround-1 then 50800 ' ineligible player
50310 if match=0 then player1=k ' eligible player
50320 if match=1 then player2=k
50330 match=1-match
50340 if match=1 then 50800 ' find player2
50400 xx=GOODRAND(1) ' if xx<0.5 then select player1 for flip, otherwise player2

50410 p=BT(player2):if xx<0.5 then p=BT(player1)
50420 yy=GOODRAND(2)
50430 winner=0:if yy<p then winner=1 ' winner=1 if coin flippled heads
50440 if xx<0.5 then 50480
50450 if winner=0 then ROUND(player1)=ROUND(player1)+1
50460 if winner=1 then ROUND(player2)=ROUND(player2)+1
50470 goto 50700
```

```
50480 if winner=0 then ROUND(player2)=ROUND(player2)+1
50490 if winner=1 then ROUND(player1)=ROUND(player1)+1

50700 rem print "player 1: ";player1;"  ";ROUNDVAL(BT(player1));"   player 2: ";player2;"
";ROUNDVAL(BT(player2));"   selected: ";int(1+2*xx);"   ";ROUNDVAL(yy):print

50800 next k
50900 return


51000 rem generate uniform random probabilitiea - atore in BT(j)
51100 for j=1 to NBTs
51200 zz=GOODRAND(3)
51300 BT(j)=.001*int(10+980*zz):XBT(j)=BT(j)
51310 print j,XBT(j)
51400 next j
51500 print
51600 gosub 54000 ' find max and average of others
51900 return


52000 rem update eliminated rounds by players
52100 for k=1 to NBTs
```

```
52200 k0=PERMUTE(k):jj=ROUND(k)
52210 TOTALS(k0,jj)=TOTALS(k0,jj)+1
52220 next k
52230 if tourneys<Ntrial-1 then 52900
52300 for k=1 to NBTs
52310 xx$=using("###",k):print xx$;"             ";
52320 zz$=STR$(int(1000*XBT(k))):zz$="0."+right$("000"+zz$,3):print zz$;"     ";
52400 for kk=0 to Nrounds
52410 print using("#######.####",TOTALS(k,kk)/Ntrial);
52420 next kk
52430 print
52500 next k
52600 print
52900 return

53000 rem generate drawsheet
53100 N=NBTs
53200 gosub 60000
53300 for j=1 to NBTs
53400 jjj=PERMUTE(j):BT(j)=XBT(jjj)
53500 next j
53900 return
```

```
54000 rem find max success probability and average of others
54100 max=0:avg=0
54200 for j=1 to NBTs
54300 avg=avg+XBT(j)
54400 if XBT(j)>max then max=XBT(j)
54500 next j
54600 avg=(avg-max)/(NBTs-1)
54900 return


60000 rem permute the integers from 1 to N
60010 rem must dimension PERMUTE(100) and INVPERM(100)
60100 for j=1 to N:PERMUTE(j)=0:next j
60200 kount=1
60300 xxx=rnd(0)
60400 yyy=int(N*xxx+1)
60500 if PERMUTE(yyy)>0 then 60300
60600 PERMUTE(yyy)=kount
60610 INVPERM(kount)=yyy
60700 kount=kount+1
60710 if kount<N+1 then 60300
60800 for j=1 to N
60810 rem print j,PERMUTE(j),INVPERM(j)
```

```
60820 next j
60830 rem print
60900 return

function GOODRAND(z)
     uu=rnd(0)
     vv=int(1000*uu)
     GOODRAND=1000*uu-vv
end function

function ROUNDVAL(z)
      ROUNDVAL=.0001*int(10000*z)
end function

function BLACKWELL(z1,z2)
         BLACKWELL=0.5+0.5*(z1-z2)
         if z2=0 then BLACKWELL=1
         if z1=0 then BLACKWELL=0
end function
******************************************************************************
```